\PassOptionsToPackage{table}{xcolor}
\documentclass[11pt,a4paper]{style/techreport}

\usepackage{mathtools}
\usepackage{subcaption}
\usepackage{array}
\usepackage{booktabs}
\usepackage[table]{xcolor}
\usepackage{colortbl}
\usepackage{multirow}
\usepackage{siunitx}
\usepackage{tabularx}

\definecolor{TableHeader}{RGB}{235,240,246}
\definecolor{TableHighlight}{RGB}{243,247,251}
\definecolor{TableGroup}{RGB}{247,248,250}
\definecolor{TableRule}{RGB}{88,101,116}
\definecolor{TableTBD}{RGB}{150,156,164}
\definecolor{TableUp}{RGB}{46,125,80}
\definecolor{TableDown}{RGB}{178,58,58}

\newcommand{\modernTableSetup}{%
  \setlength{\aboverulesep}{0pt}%
  \setlength{\belowrulesep}{0pt}%
  \setlength{\extrarowheight}{0pt}%
  \arrayrulecolor{TableRule}%
  \renewcommand{\arraystretch}{1.12}%
  \renewcommand{\tabularxcolumn}[1]{m{##1}}%
}

\newcolumntype{L}{>{\raggedright\arraybackslash}X}
\newcolumntype{C}{>{\centering\arraybackslash}X}
\newlength{\metricw}
\newlength{\metricwb}
\newcolumntype{M}[1]{S[table-format=#1,table-column-width=\metricw]}
\newcolumntype{N}[1]{S[table-format=#1,table-column-width=\metricwb]}

\providecommand{\hu}[1]{{\shortstack{#1~($\uparrow$)}}}
\providecommand{\hd}[1]{{\shortstack{#1~($\downarrow$)}}}

\providecommand{\na}{{\textcolor{TableTBD}{--}}}

\providecommand{\avgnum}[1]{\makebox[2em][r]{#1}}
\providecommand{\avgdelta}[2]{\makebox[3.1em][l]{\,\scriptsize\textcolor{#1}{#2}}}
\providecommand{\avgup}[2]{\avgnum{#1}\avgdelta{TableUp}{(+#2)}}
\providecommand{\avgdn}[2]{\avgnum{#1}\avgdelta{TableDown}{($-$#2)}}
\providecommand{\avgbase}[1]{\avgnum{#1}\avgdelta{black}{}}

\providecommand{\ours}{\textbf{RoboX}}
\providecommand{\cfg}[1]{\quad #1}

\definecolor{LinkBlue}{HTML}{1A73E8}
\usepackage[colorlinks=true,allcolors=LinkBlue]{hyperref}
\usepackage[numbers,square,sort&compress]{natbib}
\IfFileExists{xurl.sty}{\usepackage{xurl}}{}
\usepackage[capitalize]{cleveref}
\hypersetup{pdftitle={RoboX: Scaffolding End-to-End Training for Robot Manipulation Agents},
            pdfauthor={Zixing Lei, Pei Lin, Haoyang Li,
                       Anzhe Chen, Yichen Li, Gengze Zhou, Ye Wang, Chenxi Xiao,
                       Ziyuan Jiao, Weixin Li, Siheng Chen}}

\title{RoboX: Scaffolding End-to-End Training for Robot~Manipulation~Agents}
\runningtitle{RoboX: Scaffolding End-to-End Training for Robot Manipulation Agents}

\DeclareRobustCommand{\authorprofile}[2]{%
  \href{https://openreview.net/profile?id=\string~#1}{\textcolor{black}{\mbox{#2}}}%
}
\author[1,2,3,*]{\authorprofile{Zixing_Lei1}{Zixing Lei}}
\author[4,2,5,*]{\authorprofile{Pei_Lin1}{Pei Lin}}
\author[6]{\authorprofile{Haoyang_Li2}{Haoyang Li}}
\author[7]{\authorprofile{Anzhe_Chen1}{Anzhe Chen}}
\author[8,2]{\mbox{Yichen Li}}
\author[9]{\authorprofile{Gengze_Zhou1}{Gengze Zhou}}
\author[6]{\authorprofile{Ye_Wang12}{Ye Wang}}
\author[4]{\authorprofile{Chenxi_Xiao1}{Chenxi Xiao}}
\author[10]{\authorprofile{Ziyuan_Jiao1}{Ziyuan Jiao}}
\author[10,3]{\authorprofile{Weixin_Li4}{Weixin Li}}
\author[1]{\authorprofile{Siheng_Chen1}{Siheng Chen}}

\affil[1]{\mbox{\,Shanghai Jiao Tong University}}
\affil[2]{\mbox{\,Worldline Lab}}
\affil[3]{\mbox{\,Zhongguancun Academy}}
\affil[4]{\mbox{\,ShanghaiTech University}}
\affil[5]{\mbox{\,Beijing Institute for General Artificial Intelligence}}
\affil[6]{\mbox{\,Renmin University of China}}
\affil[7]{\mbox{\,Zhejiang University}}
\affil[8]{\mbox{\,Nanjing University}}
\affil[9]{\mbox{\,AIML, Adelaide University}}
\affil[10]{\mbox{\,Beihang University}}

\AddToHook{cmd/ps@firststyle/after}{%
  \setlength{\headheight}{52pt}%
  \setlength{\headsep}{8pt}%
  \fancyhead[L]{\includegraphics[trim=34.2bp -138bp 31.5bp -138bp,height=39pt]%
    {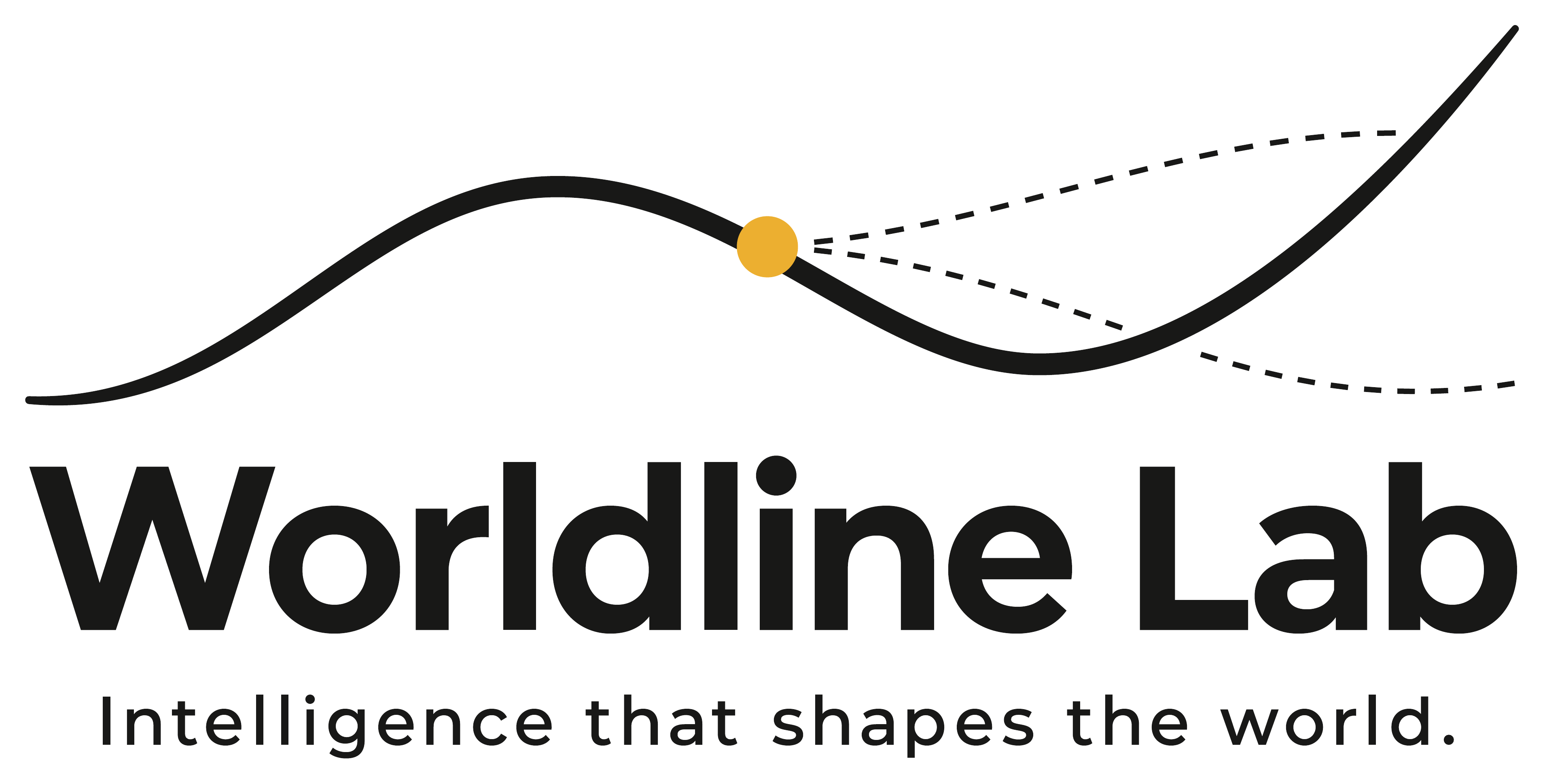}}%
}
\firstpagenote{\textsuperscript{*} These authors contributed equally.}

\let\reportabstract\abscontent
\renewcommand{\abscontent}{%
  \noindent\begin{minipage}{\linewidth}
    \centering
    \captionsetup{type=figure}
    \includegraphics[width=\linewidth]{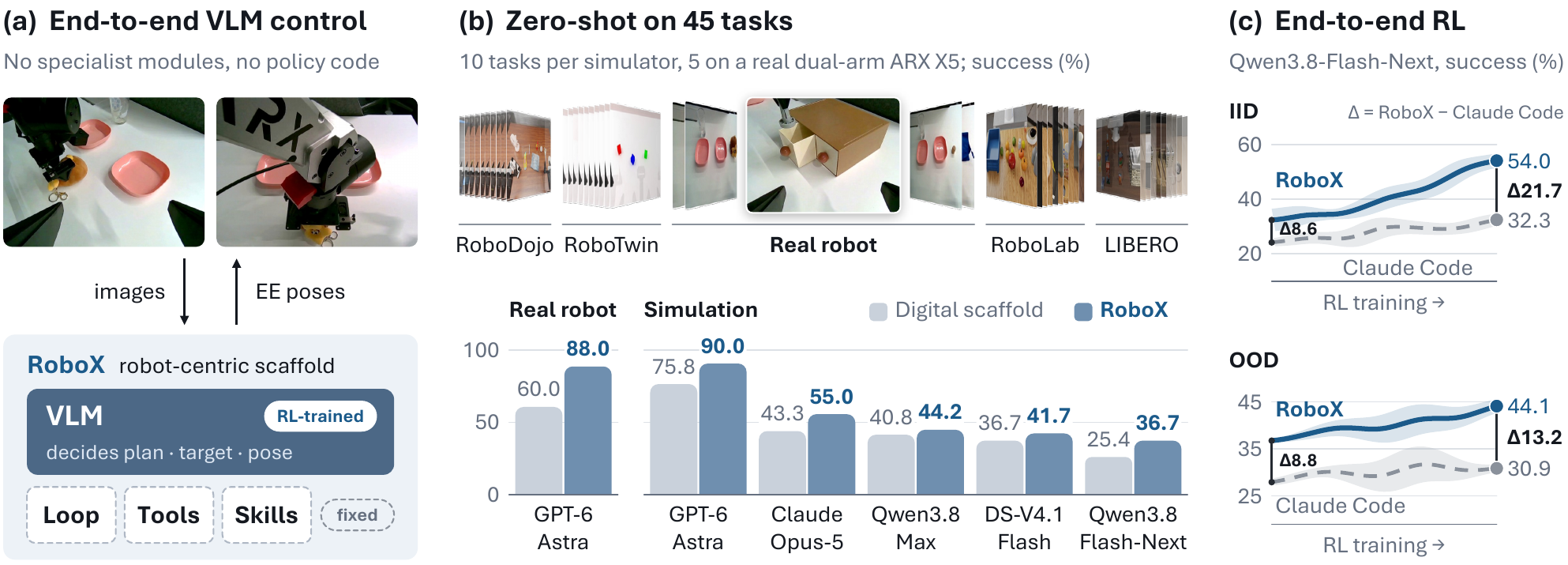}
    \caption{\textbf{RoboX for end-to-end VLM manipulation.}
    \textbf{(a)}~One VLM maps images to end-effector poses without specialists or policy code.
    \textbf{(b)}~Zero-shot success on 40 simulated tasks and five real-robot tasks.
    \textbf{(c)}~RL curves are smoothed. The gap $\Delta$ (in pp) uses raw means over steps~1--3 and~18--20 for IID and raw rates at steps~0 and~6 for 17 unseen-category OOD tasks.}
    \label{fig:teaser}
  \end{minipage}\par
  \vskip1em
  \reportabstract
}
\newcommand{\TabMain}{%
\begin{table}[!htb]
\centering
\footnotesize
\modernTableSetup
\setlength{\metricw}{0.115\textwidth}
\setlength{\metricwb}{0.135\textwidth}
\setlength{\tabcolsep}{3pt}
\caption{\textbf{Full-system scaffold comparison in simulation.} Success rate per
simulator, unweighted average, and output tokens per episode; small numbers in
\textbf{Average} give changes (pp) over each block's digital scaffold. CaP-X
supports single-arm robosuite environments and is evaluated only on LIBERO, so
four-simulator averages do not apply.}
\label{tab:main}
\begin{tabularx}{\textwidth}{L M{3.1} M{3.1} M{3.1} M{3.1} c N{3.1}}
\toprule
\rowcolor{TableHeader}
& \multicolumn{5}{c}{\textbf{Success rate (\%)}} & \multicolumn{1}{c}{\textbf{Tokens/ep}} \\
\cmidrule(lr){2-6}\cmidrule(lr){7-7}
\rowcolor{TableHeader}
\textbf{Scaffold / config} & \hu{Dojo} & \hu{Twin} & \hu{Lab} & \hu{LIBERO} & \hu{Average} & \hd{Output (k)} \\
\midrule
\rowcolor{TableGroup}
\multicolumn{7}{l}{\textit{GPT-6-Astra}} \\
\cfg{Codex}              & 43.3 & 90.0 & 70.0 & 100.0 & \avgbase{75.8} & 16.7 \\
\cfg{Bare ReAct}         & 23.3 & 90.0 & 53.3 & 83.3 & \avgdn{62.5}{13.3} & 12.4 \\
\cfg{CaP-X}              & \na & \na & \na & 56.7 & \avgbase{\na} & {\textnormal{N/A}} \\
\rowcolor{TableHighlight}
\cfg{\ours}              & 80.0 & 100.0 & 80.0 & 100.0 & \avgup{90.0}{14.2} & 14.9 \\
\addlinespace[2pt]
\rowcolor{TableGroup}
\multicolumn{7}{l}{\textit{Claude-Opus-5}} \\
\cfg{Claude Code}        & 23.3 & 63.3 & 26.7 & 60.0 & \avgbase{43.3} & 88.9 \\
\cfg{Bare ReAct}         & 16.7 & 56.7 & 33.3 & 50.0 & \avgdn{39.2}{4.2} & 76.9 \\
\cfg{CaP-X}              & \na & \na & \na & 33.3 & \avgbase{\na} & {\textnormal{N/A}} \\
\rowcolor{TableHighlight}
\cfg{\ours}              & 40.0 & 80.0 & 36.7 & 63.3 & \avgup{55.0}{11.7} & 81.9 \\
\addlinespace[2pt]
\rowcolor{TableGroup}
\multicolumn{7}{l}{\textit{Qwen3.8-Max}} \\
\cfg{Claude Code}        & 26.7 & 73.3 & 30.0 & 33.3 & \avgbase{40.8} & 142.9 \\
\cfg{Bare ReAct}         & 23.3 & 63.3 & 30.0 & 36.7 & \avgdn{38.3}{2.5} & 138.5 \\
\cfg{CaP-X}              & \na & \na & \na & 23.3 & \avgbase{\na} & {\textnormal{N/A}} \\
\rowcolor{TableHighlight}
\cfg{\ours}              & 26.7 & 80.0 & 36.7 & 33.3 & \avgup{44.2}{3.3} & 151.8 \\
\bottomrule
\end{tabularx}
\end{table}%
}

\newcommand{\TabTransfer}{%
\begin{table}[!htb]
\centering
\footnotesize
\modernTableSetup
\setlength{\metricw}{0.115\textwidth}
\setlength{\metricwb}{0.135\textwidth}
\setlength{\tabcolsep}{3pt}
\caption{\textbf{Cross-model generalization of the scaffold.} The frozen
configuration runs without per-model tuning on three open-weight models. Columns
follow Table~\ref{tab:main}, with small numbers in \textbf{Average} showing changes
(pp) over Claude Code.}
\label{tab:transfer}
\begin{tabularx}{\textwidth}{L M{3.1} M{3.1} M{3.1} M{3.1} c N{3.1}}
\toprule
\rowcolor{TableHeader}
& \multicolumn{5}{c}{\textbf{Success rate (\%)}} & \multicolumn{1}{c}{\textbf{Tokens/ep}} \\
\cmidrule(lr){2-6}\cmidrule(lr){7-7}
\rowcolor{TableHeader}
\textbf{Model / config} & \hu{Dojo} & \hu{Twin} & \hu{Lab} & \hu{LIBERO} & \hu{Average} & \hd{Output (k)} \\
\midrule
\rowcolor{TableGroup}
\multicolumn{7}{l}{\textit{DeepSeek-V4.1-Flash (MoE, 552B total, 16B active)}} \\
\cfg{Claude Code}        & 13.3 & 66.7 & 26.7 & 40.0 & \avgbase{36.7} & 273.3 \\
\rowcolor{TableHighlight}
\cfg{\ours}              & 16.7 & 83.3 & 33.3 & 33.3 & \avgup{41.7}{5.0} & 289.2 \\
\addlinespace[2pt]
\rowcolor{TableGroup}
\multicolumn{7}{l}{\textit{Qwen3.8-Flash-Next (MoE, 125B total, 6B active)}} \\
\cfg{Claude Code}        & 6.7 & 53.3 & 10.0 & 31.7 & \avgbase{25.4} & 319.0 \\
\rowcolor{TableHighlight}
\cfg{\ours}              & 16.7 & 66.7 & 33.3 & 30.0 & \avgup{36.7}{11.3} & 273.9 \\
\addlinespace[2pt]
\rowcolor{TableGroup}
\multicolumn{7}{l}{\textit{Qwen3.8-27B (dense, 27B)}} \\
\cfg{Claude Code}        & 0.0 & 16.7 & 3.3 & 0.0 & \avgbase{5.0} & 371.5 \\
\rowcolor{TableHighlight}
\cfg{\ours}              & 3.3 & 36.7 & 0.0 & 13.3 & \avgup{13.3}{8.3} & 220.7 \\
\bottomrule
\end{tabularx}
\end{table}%
}

\newcommand{\TabToolSkill}{%
\begin{table}[!htb]
\centering
\footnotesize
\modernTableSetup
\setlength{\metricw}{0.09\linewidth}
\setlength{\metricwb}{0.135\linewidth}
\setlength{\tabcolsep}{2pt}

\caption{\textbf{Tool and skill ablation} on Qwen3.8-Max and
Qwen3.8-Flash-Next. The loop stays fixed. Changes (pp) compare each variant
with the complete model, weighting the four simulators equally.
Complete models reuse the runs in Tables~\ref{tab:main}
and~\ref{tab:transfer}. Each row covers 120 episodes except the complete
Qwen3.8-Flash-Next row (150).}

\label{tab:tool_skill}

\begin{tabularx}{\linewidth}{L l c M{4.0} N{3.0}}
\toprule

\rowcolor{TableHeader}
& & \multicolumn{3}{c}{\textbf{Per episode}} \\

\cmidrule(lr){3-5}

\rowcolor{TableHeader}
\textbf{Setting} &
\textbf{Model} &
\hu{Average SR\\(\%)} &
\multicolumn{1}{c}{\hd{Turns}} &
\multicolumn{1}{c}{\hd{Out tokens\\(k)}} \\

\midrule

\rowcolor{TableHighlight}
& Qwen3.8-Max & \avgbase{44.2} & 69  & 152 \\

\rowcolor{TableHighlight}
\multirow[c]{-2}{=}{\ours{} (complete)}
& Qwen3.8-Flash-Next & \avgbase{36.7} & 98  & 274 \\

\addlinespace[2pt]

& Qwen3.8-Max & \avgdn{41.7}{2.5} & 74  & 144 \\

\multirow[c]{-2}{=}{without skills}
& Qwen3.8-Flash-Next & \avgdn{34.2}{2.5} & 107 & 293 \\

\addlinespace[2pt]

& Qwen3.8-Max & \avgdn{37.5}{6.7} & 80  & 162 \\

\multirow[c]{-2}{=}{minimal tools}
& Qwen3.8-Flash-Next & \avgdn{26.7}{10.0} & 101 & 294 \\

\addlinespace[2pt]

& Qwen3.8-Max & \avgdn{25.8}{18.3} & 55  & 146 \\

\multirow[c]{-2}{=}{granular tools}
& Qwen3.8-Flash-Next & \avgdn{25.0}{11.7} & 106 & 310 \\

\bottomrule
\end{tabularx}
\end{table}%
}

\newcommand{\TabRolloutGroups}{%
\begingroup
\captionsetup*{type=table}
\centering
\footnotesize
\modernTableSetup
\setlength{\metricw}{0.185\linewidth}
\setlength{\metricwb}{0.125\linewidth}
\setlength{\tabcolsep}{2.2pt}
\caption{\textbf{Rollout groups from the IID training runs in
Figure~\ref{fig:rl-iid}} ($G{=}8$ rollouts per group; 96 groups per 3-step
window, 640 over 20 steps). Columns report all-failure ($0/8$ successes) and
mixed ($1/8$--$7/8$) group shares; the remaining groups reach $8/8$ successes.}
\label{tab:rl_groups}
\begin{tabularx}{\linewidth}{L M{2.1} N{2.1} M{2.1} N{2.1}}
\toprule
\rowcolor{TableHeader}
& \multicolumn{2}{c}{\hd{\textbf{All-failure (\%)}}} & \multicolumn{2}{c}{\hu{\textbf{Mixed (\%)}}} \\
\cmidrule(lr){2-3}\cmidrule(lr){4-5}
\rowcolor{TableHeader}
\textbf{Training window} & {\textbf{Claude Code}} & {\ours{}} & {\textbf{Claude Code}} & {\ours{}} \\
\midrule
Steps 1--3         & 30.2 & {\textbf{8.3}} & 69.8 & {\textbf{91.7}} \\
Steps 18--20       & 17.7 & {\textbf{1.0}} & 80.2 & {\textbf{93.8}} \\
\rowcolor{TableHighlight}
All 20 steps       & 24.4 & {\textbf{5.3}} & 75.0 & {\textbf{92.3}} \\
\bottomrule
\end{tabularx}
\par
\endgroup
}

\begin{document}
\begin{abstract}
Frontier vision-language models (VLMs) such as GPT-6-Astra can now select
visual targets and generate end-effector poses from fresh observations. A key
question is how to organize physical interaction so this capability executes
reliably and improves via end-to-end reinforcement learning (RL). Policy-code
scaffolds such as CaP-X delegate grounding and control to specialist models and
motion primitives, leaving key decisions outside the VLM and end-to-end
learning. Digital scaffolds such as Codex and Claude Code keep these decisions
in the model, but coding-oriented execution causes failures and long trajectories that hinder RL.
We introduce RoboX, a robot manipulation scaffold designed for end-to-end RL, keeping perception-to-action decisions within a single trainable VLM. RoboX combines closed-loop planning, batched geometric tools, and feedback-driven skills to improve RL cold starts and rollout efficiency, with handoff-aligned segments supporting long-trajectory training. Compared with
Codex, RoboX raises GPT-6-Astra's zero-shot success from 75.8\% to 90.0\%
across four simulators and from 60.0\% to 88.0\% on a real robot.
RoboX further improves the effectiveness of end-to-end RL, yielding success-rate gains of 21.6 percentage points (pp) on in-distribution tasks and 7.4~pp on unseen-category tasks, compared with 8.5~pp and 2.9~pp under Claude Code, respectively.
\end{abstract}
\maketitle

\section{Introduction}\label{sec:intro}
Vision-language models (VLMs) offer zero-shot generalization for
robot manipulation, as demonstrated by systems such as CaP-X~\citep{capx}.
These systems combine VLM reasoning with specialist perception and grasping
networks or scripted motion primitives, reflecting the limited low-level
manipulation capabilities of VLMs at the time of their development
(Table~\ref{tab:compare}). More recently, the research community has found
that frontier VLMs can directly select visual targets and generate
continuous end-effector poses from fresh observations, revising their actions
through physical feedback~\citep{zhang2026unexpectedrobotpolicyearly}. This capability opens an opportunity to place
visual grounding and action decisions within a single VLM, supported by a
scaffold that organizes interaction and provides deterministic computation
(Figure~\ref{fig:teaser}a).
We evaluate these decisions zero-shot and use end-to-end reinforcement
learning (RL) to optimize both visual grounding and action selection for task success.
\newcommand{\cmark}{\textcolor{TableUp}{\ding{51}}}
\newcommand{\xmark}{\textcolor{TableTBD}{\ding{55}}}
\newcommand{\pmark}{\textcolor{TableRule}{\scalebox{1.05}{$\circ$}}}
\newcommand{\thdr}[1]{{\renewcommand{\arraystretch}{0.95}\begin{tabular}[c]{@{}c@{}}\rule{0pt}{2.2ex}#1\rule[-0.8ex]{0pt}{0pt}\end{tabular}}}
\newcommand{\tdate}[1]{{\scriptsize\textcolor{TableRule}{#1}}}

\begin{table}[!t]
\centering
\scriptsize
\modernTableSetup
\setlength{\tabcolsep}{2.8pt}
\caption{\textbf{Comparison of robot manipulation paradigms and agent scaffolds.}
The RL column describes the original systems, before our RL adaptation of Claude Code.
\cmark{} supported, \xmark{} unsupported, \pmark{} subtask- or script-level loops or RL with frozen specialists.}
\label{tab:compare}
\begin{tabularx}{\textwidth}{L c c c c c c c c c}
\toprule
\rowcolor{TableHeader}
\rule[-0.6ex]{0pt}{2.4ex}%
& & \multicolumn{3}{c}{\textbf{End-to-end VLM control}}
& \multicolumn{4}{c}{\textbf{Robot-centric scaffold}}
& \multicolumn{1}{c}{\textbf{Training}} \\
\cmidrule(lr){3-5}\cmidrule(lr){6-9}\cmidrule(l){10-10}
\rowcolor{TableHeader}
\textbf{System}
& \textbf{Date}
& \thdr{\textbf{Zero-}\\\textbf{shot}}
& \thdr{\textbf{Specialist-}\\\textbf{free}}
& \thdr{\textbf{Direct}\\\textbf{EE pose}}
& \thdr{\textbf{Task}\\\textbf{plan}}
& \thdr{\textbf{Step-level}\\\textbf{loop}}
& \thdr{\textbf{Geometric}\\\textbf{tools}}
& \thdr{\textbf{Procedural}\\\textbf{skills}}
& \thdr{\textbf{End-to-end}\\\textbf{VLM RL}} \\
\midrule
\rowcolor{TableGroup}
\multicolumn{10}{l}{\textit{VLA-based control}} \\
\cfg{RT-2~\citep{brohan2023rt2}, $\pi_{0.5}$~\citep{black2025pi05}, Qwen-RobotManip~\citep{yuan2026qwenrobotmanip}}
  & \tdate{2023--2026} & \xmark & \cmark & \cmark & \xmark & \cmark & \xmark & \xmark & \xmark \\
\addlinespace[2pt]
\rowcolor{TableGroup}
\multicolumn{10}{l}{\textit{Code, constraints \& specialist modules}} \\
\cfg{CaP~\citep{liang2022cap}, VoxPoser~\citep{huang2023voxposer}, ReKep~\citep{huang2024rekep}}
  & \tdate{2022--2024} & \cmark & \xmark & \xmark & \cmark & \xmark & \xmark & \xmark & \xmark \\
\cfg{MOKA~\citep{liu2024moka}, Manipulate-Anything~\citep{duan2024manipulateanything}}
  & \tdate{2024.03--06} & \cmark & \xmark & \xmark & \cmark & \pmark & \xmark & \xmark & \xmark \\
\cfg{CaP-X~\citep{capx}}
  & \tdate{2026.03} & \cmark & \xmark & \xmark & \cmark & \pmark & \xmark & \xmark & \pmark \\
\addlinespace[2pt]
\rowcolor{TableGroup}
\multicolumn{10}{l}{\textit{Discrete visual \& action prompting}} \\
\cfg{PIVOT~\citep{nasiriany2024pivot}}
  & \tdate{2024.02} & \cmark & \cmark & \xmark & \xmark & \cmark & \xmark & \xmark & \xmark \\
\cfg{Show-Harness~\citep{chen2026showharness}}
  & \tdate{2026.09} & \cmark & \cmark & \xmark & \cmark & \cmark & \xmark & \xmark & \xmark \\
\addlinespace[2pt]
\rowcolor{TableGroup}
\multicolumn{10}{l}{\textit{Direct VLM control}} \\
\cfg{Claude Code~\citep{anthropic2025claudecode}, Codex~\citep{openai2025codex}}
  & \tdate{2025.02--04} & \cmark & \cmark & \cmark & \cmark & \pmark & \xmark & \xmark & \xmark \\
\cfg{uni-robot-agent~\citep{yuan2026unirobotagent}}
  & \tdate{2026.11} & \cmark & \xmark & \cmark & \cmark & \cmark & \cmark & \cmark & \xmark \\
\rowcolor{TableHighlight}
\cfg{\ours{}}
  & {\scriptsize\textbf{Ours}} & \cmark & \cmark & \cmark & \cmark & \cmark & \cmark & \cmark & \cmark \\
\bottomrule
\end{tabularx}
\end{table}

Realizing this opportunity requires a scaffold that organizes observations,
tool use, and action execution around the VLM's growing
capabilities~\citep{yang2024sweagent,wang2024codeact}. Existing policy-code scaffolds
built around specialist perception models and predefined motion primitives
provide support for physical execution, but retain a division of responsibility
that places key grounding and control decisions outside the VLM
(Table~\ref{tab:compare}), limiting the scope of end-to-end learning.
Digital scaffolds such as Codex~\citep{openai2025codex} and
Claude Code~\citep{anthropic2025claudecode} offer flexible, model-driven tool
interaction, making them a natural starting point for bringing these decisions
into a single agent. Their coding-oriented execution, however, does not
suit physical manipulation. Motions committed without fresh observations cannot
adapt to slip or unexpected contact, while ad-hoc geometric scripts, redundant
observations, and unverified retries exhaust interaction budgets and context
windows. The resulting failures and long trajectories also hinder RL: low
cold-start success leaves rollout groups without successful examples, while
accumulated multi-camera turns strain memory and raise training cost. A
scaffold for this setting must therefore keep perception-to-action decisions
learnable within the VLM and organize physical interaction to support both
effective execution and efficient learning.

We introduce \textbf{RoboX}, a scaffold that keeps perception-to-action
decisions within a single trainable VLM and structures physical interaction
through an interaction loop, deterministic tools, and procedural skills
(Figure~\ref{fig:teaser}a). The VLM plans subgoals, selects visual targets,
generates end-effector poses, and revises actions from feedback. In support,
the loop pairs task-level planning with single-step closed-loop execution,
requiring fresh observations before feedback-dependent motions and summarizing
task state via context handoffs near the window limit; the tools supply
geometry and reachability checks while batching calls to cut routine overhead;
and the skills guide informative view selection and physical outcome
verification. Together, these mechanisms raise cold-start success and curb
unproductive exploration. Fixing this scaffold then supports end-to-end RL of
the full VLM: higher initial success cuts zero-gradient all-failure groups to
supply learning signals, policy gradients update only generated decisions
across handoff-aligned segments within memory limits while tools stay fixed,
and bounded length-penalized returns shorten trajectories without sacrificing
success.

We evaluate RoboX across four simulators and on a dual-arm ARX~X5 robot.
\textbf{Zero-shot manipulation.}
RoboX raises simulation success at similar token cost with fixed model weights
(Figure~\ref{fig:teaser}b). GPT-6-Astra improves
from 75.8\% with Codex to 90.0\% with RoboX, and Claude-Opus-5 from
43.3\% with Claude Code to 55.0\% with RoboX. On hardware, GPT-6-Astra improves
from 60.0\% with Codex to 88.0\% with RoboX. With GPT-6-Astra, RoboX reaches
100.0\% on LIBERO compared with 56.7\% for CaP-X, and 80.0\% on long-horizon
RoboDojo tasks versus 23.3\% for the bare ReAct control.
On all 50 RoboTwin tasks with Qwen3.8-Flash-Next, RoboX solves 52 of
100 episodes within 150 turns, compared with 23 for
\emph{uni-robot-agent}~\citep{yuan2026unirobotagent}
(Section~\ref{sec:exp:unirobo}). Ablations
show that dropping intra-step batching or geometric tools lowers success,
while removing procedural skills increases interaction turns, illustrating
how scaffold design affects both success and trajectory efficiency.
\textbf{End-to-end reinforcement learning.}
Transferred unchanged to three open-weight models, RoboX lifts cold-start
success on each. In Figure~\ref{fig:teaser}c, training Qwen3.8-Flash-Next
end-to-end widens RoboX's absolute success-rate advantage over Claude Code from 8.6~pp to
21.7~pp on in-distribution (IID) tasks and from 8.8~pp to 13.2~pp on
17 out-of-distribution (OOD) tasks from unseen categories. Across IID training,
RoboX cuts the share of all-failure groups from
24.4\% to 5.3\% (Table~\ref{tab:rl_groups}), supporting learning-signal
availability. RL also improves zero-shot success on seen-category
OOD tasks and raises success on precision assembly from 18.8\% to 43.8\%.

Our contributions are threefold: (1) we show that frontier VLMs can control
robots zero-shot, mapping camera images directly to end-effector poses without
specialist low-level modules or policy code, with validation across four simulators and a real robot;
(2) we propose RoboX, which retains perception-to-action decisions in a single
trainable VLM and organizes physical feedback and deterministic computation to
improve cold-start success and interaction efficiency; and (3) we demonstrate
that the same scaffold supports end-to-end agentic RL, widening its advantage
over a digital scaffold on both IID and OOD manipulation tasks.
\section{Related Work}\label{sec:related}

\textbf{VLMs for robot manipulation.}
Although frontier and open-weight VLMs have scaled
rapidly~\citep{openai2023gpt4,geminiteam2023gemini,alayrac2022flamingo,liu2023llava,bai2023qwenvl,wang2024qwen2vl,bai2025qwen25vl,chen2023internvl,deitke2024molmo},
limits in fine-grained perception~\citep{fu2024blink} and 3D spatial
reasoning~\citep{chen2024spatialvlm,cheng2024spatialrgpt} steered prior
systems toward indirect pipelines (Table~\ref{tab:compare}): sequencing
skills~\citep{ahn2022saycan,huang2022inner,driess2023palme} or generating
code, value maps, keypoint constraints, and
affordances~\citep{liang2022cap,huang2023voxposer,huang2024rekep,liu2024moka,duan2024manipulateanything,yuan2024robopoint,capx}
atop frozen perception
specialists~\citep{kirillov2023sam,liu2023groundingdino,yang2024depthanything}
and scripts; prompting over discrete visual markers or
proposals~\citep{nasiriany2024pivot,chen2026showharness} instead of continuous
6-DoF poses; or training demonstration-bound
VLAs~\citep{brohan2023rt2,oxe2023,kim2024openvla,black2024pi0,geminirobotics2025,zawalski2024ecot,yuan2026qwenrobotmanip,deng2026facet0,li2026hydra0,cai2026tau0}
and callable VLA tools~\citep{lei2026towards} at the expense of zero-shot
generality. RoboX uses a single end-to-end trainable VLM for zero-shot
closed-loop control, predicting continuous metric end-effector poses directly
from raw images without frozen perception specialists.

\textbf{Scaffolds from digital coding to physical manipulation.}
Digital scaffolds combine reasoning-acting~\citep{yao2022react},
reflection~\citep{shinn2023reflexion}, tool and code
use~\citep{schick2023toolformer,wang2024codeact}, skill
libraries~\citep{wang2023voyager}, and context
management~\citep{packer2023memgpt} for coding, web, and computer
agents~\citep{jimenez2023swebench,yang2024sweagent,zhou2023webarena,xie2024osworld,anthropic2025claudecode,openai2025codex},
yet fail in irreversible, metric, partially observed manipulation via
open-loop plans, ad-hoc geometry probes, and reliance on termination reports. Embodied
studies target state~\citep{yoneda2023statler},
memory~\citep{hu2026agentmemory}, recovery~\citep{liu2023reflect,duan2024aha,liu2026liberorecover},
and test-time compute~\citep{dao2026direct} under horizon
decay~\citep{fan2026robospa}; concurrent work studies
navigation~\citep{lei2026scaffoldnav,li2026agenticnav} or manipulation via
safety-wrapped coding agents~\citep{xu2026codingharness}, closed-loop
execution~\citep{ding2026zetta}, discrete candidates~\citep{chen2026showharness},
or inference-only specialist-assisted pose control~\citep{yuan2026unirobotagent}
(Table~\ref{tab:compare}). RoboX scaffolds specialist-free pose control with
task-level planning and single-step closed-loop execution, batched geometry,
and procedural skills. We report
pass@1, output tokens, and turns beyond success-only
benchmarks~\citep{liu2023libero,mu2025robotwin,li2024simplerenv,robodojo,robolab}.

\textbf{Reinforcement learning for embodied and tool-using agents.}
Policy gradient~\citep{schulman2017ppo} and group-relative
RL~\citep{shao2024deepseekmath} align multi-step tool use, yet manipulation RL
hinges on the learnable boundary:
VLAs~\citep{brohan2023rt2,kim2024openvla,black2024pi0,yuan2026qwenrobotmanip}
adapt action policies at the cost of open-ended reasoning, whereas
CaP-X~\citep{capx} optimizes code atop frozen specialists and scripts
(Table~\ref{tab:compare}), leaving localization and contact recovery unlearned.
End-to-end RL on a pose-predicting VLM removes specialist ceilings, but digital
scaffolds~\citep{anthropic2025claudecode,openai2025codex} bloat rollouts and
depress open-weight cold start into zero-advantage failure groups. RoboX
improves cold start and trims rollouts via batched geometry and procedural
skills, splitting at handoffs for end-to-end RL with outcome and efficiency
rewards.

\section{RoboX}\label{sec:method}
\begin{figure}[!htb]
\centering
\includegraphics[width=\textwidth]{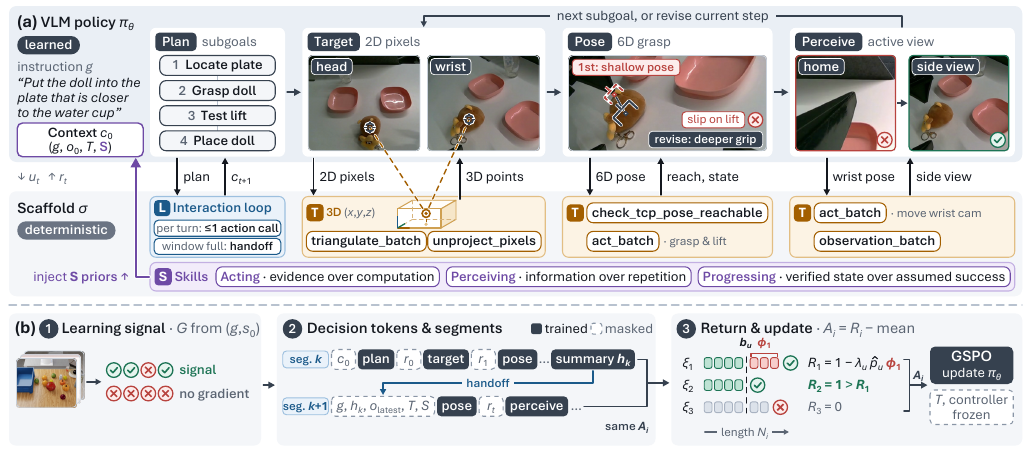}
\caption{\textbf{Overview of RoboX.}
\textbf{(a)}~Conditioned on procedural skills $S$ in context $c_0$, VLM policy $\pi_\theta$ plans subgoals, selects multi-view 2D targets, proposes and revises 6D grasp poses, and moves a wrist camera for informative views, supported by loop $L$ and tools $T$.
\textbf{(b)}~With $\sigma = (L, T, S)$ fixed, GSPO updates $\pi_\theta$ on unmasked decision tokens across handoff segments using length-penalized returns. Rollout groups are schematic ($G{=}8$ in experiments).}
\label{fig:overview}
\end{figure}
\subsection{Problem Formulation}\label{sec:method:formulation}
Given a language instruction $g$ and a partially observed initial scene
$s_0$, a VLM policy $\pi_\theta$ controls a robot through a scaffold
$\sigma = (L, T, S)$: an interaction loop, a tool interface, and procedural
skills. Observations $o_t$ contain multi-view images, camera calibration, and
measured robot state. Starting from context $c_0 = (g, o_0, T, S)$, the VLM
generates $a_t \sim \pi_\theta(\cdot \mid c_t)$, including tool invocation $u_t$
for observation ($\mathcal{U}_{\mathrm{obs}}$), geometric computation
($\mathcal{U}_{\mathrm{geom}}$), or actuation ($\mathcal{U}_{\mathrm{act}}$).
Actuation calls specify continuous end-effector poses and gripper states,
which a fixed low-level controller outside $\sigma$ tracks.
The scaffold executes $u_t$, returns $r_t$, and updates context as
$c_{t+1} = L(c_t, a_t, r_t)$. Under a shared interaction budget $B$, an episode yields a trajectory
$\xi = (c_0, a_0, r_0, \dots, a_{\tau-1}, r_{\tau-1}) \sim p_{\pi_\theta,\sigma}$.
An independent judge assigns task success $y(\xi) \in \{0,1\}$; interaction
cost is $C(\xi) = (N_{\mathrm{tok}}, \tau)$, the total output tokens and turns.
We seek high expected success
$\mathcal{J}(\theta,\sigma) = \mathbb{E}_{\xi \sim p_{\pi_\theta,\sigma}}[y(\xi)]$
with efficient interaction along two axes:
\textbf{scaffolding} (Section~\ref{sec:method:scaffold}) fixes $\theta$ and
designs $\sigma$ to improve zero-shot success and interaction efficiency;
\textbf{agentic reinforcement learning} (Section~\ref{sec:method:rl}) fixes
$\sigma$ and optimizes $\theta$ end-to-end to increase success while
encouraging shorter successful trajectories. We call
$\mathcal{J}(\theta_0,\sigma)$ at the initial weights $\theta_0$, before any RL,
the \emph{cold-start success} under $\sigma$.

\subsection{Robot-Centric Scaffold Design}\label{sec:method:scaffold}
Physical manipulation entails irreversible execution deviations, 2D-to-3D metric
geometry, and partial observability. RoboX designs $\sigma = (L, T, S)$ with two
objectives (Figure~\ref{fig:overview}a). First, visual grounding, task planning,
and feedback-driven action revision stay in $\pi_\theta$, while $\sigma$
supplies deterministic computation and procedural priors. Second, curbing
digital scaffolds' open-loop drift, geometric overhead, and unverified retries
raises cold-start success and shortens rollouts for zero-shot control and RL. To
isolate removing the digital scaffold, a bare ReAct control
$\sigma_0 = (L_0, T_0, S_0)$ keeps a basic loop $L_0$ without subgoals or
handoffs, a basic robot API $T_0$, and plain documentation $S_0$ without skills.

\leavevmode\phantomsection\textbf{Interaction loop $L$: task-level planning with single-step execution.}\label{sec:method:loop}
Digital scaffolds often commit in a single turn to a multi-step action sequence
and inspect the outcome afterward. In physical manipulation, slip and
unexpected contact cannot be rolled back, and the termination reason reflects motor
termination rather than object state, so open-loop sequences quickly drift;
conversely, purely reactive control struggles to coordinate multi-stage tasks.
RoboX decouples task-level subgoal planning from local action commitment. From
$(g, o_0)$, the VLM maintains an ordered subgoal plan
$\mathcal{P}_t = (z_1, \dots, z_M)$ with active index $m_t$ in context, updates
$(\mathcal{P}_t, m_t)$ as needed from fresh feedback, and commits to at most one
local action call ($u_t \in \mathcal{U}_{\mathrm{act}}$) per turn. While pursuing
$z_{m_t}$, the model may first query
$\mathcal{U}_{\mathrm{obs}} \cup \mathcal{U}_{\mathrm{geom}}$ to reduce
geometric uncertainty before issuing that action call (\texttt{act\_batch}).
Here, a single step is defined as one local action call: it may group multiple transition poses
under a single gripper command when those poses can be determined upfront from
current information, whereas any subsequent motion whose choice depends on new
physical evidence requires ending the current call and acquiring a fresh
observation (\texttt{observation\_batch}) first. When the new observation
confirms $z_{m_t}$, execution advances to $m_t + 1$; if contact stalls or a
grasp slips, the model prioritizes revising the current local action while
retaining valid downstream subgoals. When accumulated
context approaches the window limit at turn $t_k$, $L$ triggers a \textbf{context
handoff} that generates a compact state summary and reinitializes the active
window:
\begin{equation}
h_k \sim \pi_\theta(\cdot \mid c_{t_k}), \qquad
c_k^{\mathrm{new}} = (g, h_k, o_{\mathrm{latest}}, T, S),
\label{eq:handoff}
\end{equation}
where $o_{\mathrm{latest}}$ is the latest observation and $h_k$ records
verified subgoals, contact evidence, uncertainties, and the remaining
plan $(\mathcal{P}_{t_k}, m_{t_k})$. In RL we also retain the eight latest
turns (Section~\ref{sec:exp:setup}).

\leavevmode\phantomsection\textbf{Tool interface $T$: metric offloading and intra-step batching.}\label{sec:method:tools}
The VLM selects pixels and proposes poses. Five tools
(Table~\ref{tab:toolset}) handle sensing, deterministic geometry, and motion.
For triangulation, the largest distance from the estimated 3D point to any
input ray measures how well the views agree. A large gap prompts the model
to recheck the pixel matches before moving.

\begin{table}[!htb]
\centering
\footnotesize
\modernTableSetup
\setlength{\tabcolsep}{4pt}
\caption{\textbf{RoboX's five core tools.} The VLM chooses the target pixels and poses.}
\label{tab:toolset}
\begin{tabularx}{\linewidth}{l L}
\toprule
\rowcolor{TableHeader}
\textbf{Tool} & \textbf{Operation exposed to the model} \\
\midrule
\texttt{observation\_batch}         & Synchronized camera images, calibration, and arm states \\
\texttt{unproject\_pixels}          & Pixels to calibrated rays or intersections with a plane \\
\texttt{triangulate\_batch}         & Matched pixels to 3D points with ray-gap diagnostics \\
\texttt{check\_tcp\_pose\_reachable} & Candidate pose feasibility without moving the robot \\
\texttt{act\_batch}                 & Gripper, absolute/relative end-effector motion, joint reset \\
\bottomrule
\end{tabularx}
\end{table}

The VLM can batch requests for camera views, 3D points, or pose checks.
A motion call can group predetermined waypoints under one gripper command.
It returns the measured arm state and a termination reason such as
\texttt{converged}. The model requests fresh images separately through
\texttt{observation\_batch}. This separation reduces the number of turns
$\tau$ while preserving visual feedback for decisions that depend on the
outcome of a motion.

\leavevmode\phantomsection\textbf{Procedural skills $S$: behavioral priors for physical evidence.}\label{sec:method:skills}
While loop $L$ specifies when feedback is acquired and local decisions are
made, the procedural skills $S$ encode reusable priors as
structured documents in $c_0$ to counter habits
such as re-inspecting occluded views, trusting a nominal \texttt{converged}
reason, or advancing on unconfirmed grasps. These documents guide the VLM's
decisions; visual targets, action parameters, and feedback interpretation
remain model-generated across three aspects:
\textbf{(i) Acting (evidence over computation)} guides the model to test
geometric predictions against measured feedback, treat computed 3D targets as
coarse initial estimates, shrink step sizes near contact for wrist-camera
visual servoing~\citep{hutchinson1996servo}, and prioritize
command-to-measured pose residuals over termination reasons as contact or
obstruction cues to verify with observations.
\textbf{(ii) Perceiving (information over repetition)} prompts the model to
identify missing physical or geometric information before observing, choose a
view that reveals it (fixed cameras for identity and layout, wrist cameras for
lateral alignment, side views for height and depth), actively change viewpoints
under occlusion such as moving an idle bimanual arm as a side
camera~\citep{bajcsy1988active}, and re-observe
when motion may have altered the scene.
\textbf{(iii) Progressing (verified state over assumed success)} instructs the
model to advance $m_t \to m_t + 1$ only on observable evidence, checking
gripper readings and images after closure, confirming object motion via a test
lift before transport, and addressing reachability failures, unexpected
contact, or repeated stagnation via targeted local revisions.

\Needspace{5\baselineskip}
\subsection{Agentic Reinforcement Learning}\label{sec:method:rl}
Section~\ref{sec:method:scaffold} fixes $\theta$ and designs $\sigma$; here we
fix $\sigma$ and optimize $\theta$ for the same success
$\mathcal{J}(\theta,\sigma)$ and cost $C(\xi)$. The objective is
scaffold-agnostic, but $\sigma$ supplies its inputs
(Figure~\ref{fig:overview}b): whether a rollout group carries a learning
signal, which tokens are trained and how trajectories are segmented, and how
the return trades success against efficiency. We freeze $T$ and the low-level controller
and train $\pi_\theta$ end-to-end.

\textbf{(1) Learning signal.}
For each initial state $(g,s_0)$, the rollout policy $\pi_{\mathrm{old}}$
samples $G$ trajectories $\xi_i \sim p_{\pi_{\mathrm{old}},\sigma}$, and we
learn online from their return differences. With per-state success rate
$p_\sigma = \mathbb{E}[y(\xi)\mid g,s_0]$, an all-failure group
($R_i{=}A_i{=}0$) yields zero gradient with probability $(1-p_\sigma)^G$,
while mixed groups provide task-completion signal. Gains in $p_\sigma$ from
$L$, $T$, and $S$ thus yield more informative groups, especially on hard tasks. $S$ also shapes the initial trajectory distribution, so exploration
starts from feedback-driven revision rather than unverified retries.

\textbf{(2) Decision tokens and handoff-aligned segments.}
The division of labor in Section~\ref{sec:method:scaffold} becomes the gradient
mask. Policy gradients apply only to newly generated tokens (reasoning, tool
calls, and handoff summaries), covering subgoal planning and revision, 2D
target-pixel selection, and continuous 6D end-effector pose and gripper
commands; input context and tool returns $r_t$ are masked. Since $T$ carries
the deterministic geometry, credit is not spread over ad-hoc calculation
scripts; since $L$ conditions each feedback-dependent decision on a fresh
observation, revisions appear as tokens that can be reinforced.
Long episodes, often over a hundred multi-camera turns, can exceed context and
memory limits, so we reuse the $K-1$ handoffs of $L$
(Equation~\ref{eq:handoff}) to partition $\xi$ into $K$ segments, each a
separate training sequence with the same final return. Segment boundaries match
the rollout's context boundaries, so each token's training context equals its
sampling context. The summary $h_k$ is trained where it is generated and masked
where it is copied into $c_k^{\mathrm{new}}$, so what to keep at a handoff is
also learned.

\begingroup
\setlength{\abovedisplayskip}{6pt plus 1pt minus 2pt}
\setlength{\belowdisplayskip}{6pt plus 1pt minus 2pt}
\setlength{\abovedisplayshortskip}{2pt plus 1pt}
\setlength{\belowdisplayshortskip}{4pt plus 1pt minus 1pt}
\textbf{(3) Return and update.} At step $u$, we use
\begin{equation}
R_i = y_i(1-\lambda_u\hat p_u\phi_i), \quad
\phi_i = \operatorname{clip}\!\Bigl(\frac{N_i-b_u}{b_u},\,0,\,1\Bigr),
\label{eq:reward}
\end{equation}
where $y_i=y(\xi_i)$ is the judge outcome, $N_i$ counts newly generated tokens,
$b_u$ is a successful-length reference for the task instance, $\hat p_u$
is its recent mean success rate, and $0<\lambda_u<1$ decays over training. Both
statistics incorporate the current batch, and $\phi_i=0$ for failures or when
no positive reference exists. The bounded penalty encourages shorter successful
interactions while keeping every successful trajectory's return above that of
a failure: successes earn at least $1-\lambda_u$ and failures zero. The lower
clip exempts successes shorter than the reference, and $\hat p_u$ reduces the
penalty on tasks with low recent success. In all-success groups, differing penalties
still provide an efficiency signal.

Following Group Sequence Policy Optimization
(GSPO)~\citep{zheng2025gspo}, we center returns within each group,
$A_i = R_i - \frac{1}{G}\sum_{j=1}^G R_j$, omitting standard-deviation
normalization to preserve the scale of return differences in low-variance
groups, and apply importance ratios and clipping per handoff segment. With
$K_i$ segments in trajectory $i$ and $\mathcal{I}_i^{(k)}$ indexing the
unmasked tokens of segment $k$, the length-normalized ratio is
\begin{equation}
s_i^{(k)}(\theta)=\exp\!\Bigl(\frac{1}{|\mathcal{I}_i^{(k)}|}
\sum_{n\in\mathcal{I}_i^{(k)}}
\log\frac{\pi_\theta(w_{i,n}\mid x_{i,n})}{\pi_{\mathrm{old}}(w_{i,n}\mid x_{i,n})}\Bigr),
\label{eq:seq-ratio}
\end{equation}
where $x_{i,n}$ is the multimodal segment context of token $w_{i,n}$. All
segments of a trajectory share its undiscounted advantage $A_i$. With
$\ell(a,s)=\min\{s\,a,\bar s\,a\}$ and
$\bar s=\operatorname{clip}(s,1-\epsilon,1+\epsilon)$, the objective is
\begin{equation}
\mathcal{L}_{\mathrm{RL}}(\theta)=\mathbb{E}\Bigl[\frac{1}{\sum_i K_i}
\sum_{i=1}^{G}\sum_{k=1}^{K_i}\ell\bigl(A_i,\,s_i^{(k)}(\theta)\bigr)\Bigr].
\label{eq:rl-objective}
\end{equation}
We maximize the objective in Equation~\eqref{eq:rl-objective} over rollout groups.
\par
\endgroup

\section{Experiments}\label{sec:exp}
We evaluate RoboX's zero-shot manipulation
(Section~\ref{sec:exp:zeroshot}) and end-to-end RL gains, generalization,
and trajectory efficiency (Section~\ref{sec:exp:rl}).

\subsection{Experimental Setup}\label{sec:exp:setup}

\textbf{Zero-shot evaluation.}
We evaluate 10 tasks per simulator on RoboDojo~\citep{robodojo},
RoboTwin~\citep{mu2025robotwin}, RoboLab~\citep{robolab}, and
LIBERO~\citep{liu2023libero}. We use three scenes per task and one attempt
per scene (pass@1), giving 120 episodes across four simulators.
In Table~\ref{tab:transfer}, Qwen3.8-Flash-Next uses six scenes per LIBERO
task (150 episodes total). We weight simulator success rates equally,
compute changes before rounding, and count output tokens on both successes
and failures. In Table~\ref{tab:main}, runs
that exhaust the 180-minute budget or the turn limit count as failures.
GPT-6-Astra and Claude-Opus-5 have 300 turns and Qwen3.8-Max has 150.
On the dual-arm ARX~X5, an operator scores five trials per task across five
tasks, with randomized scaffold order and a budget of 300 tool rounds.

\textbf{Baselines.}
In Table~\ref{tab:main}, scaffolds share the same initial states, sensor
access, controller, and budgets within each model. We compare RoboX with Codex~\citep{openai2025codex}
for GPT-6-Astra and Claude Code~\citep{anthropic2025claudecode} for the
other models. We also evaluate bare ReAct~\citep{yao2022react}
($\sigma_0$ in Section~\ref{sec:method:scaffold}) on all four simulators
and CaP-X~\citep{capx} on LIBERO. Section~\ref{sec:exp:unirobo} reports a separate comparison
on all 50 RoboTwin tasks.

\textbf{Reinforcement learning.}
We train Qwen3.8-Flash-Next with RoboX or Claude Code from identical
weights using the objective in Section~\ref{sec:method:rl}. Both runs use
$G{=}8$ rollouts per group, a 300-turn limit and a 262,144-token window.
Handoffs at 176,000 tokens retain the summary and the eight latest turns.
We use Muon~\citep{jordan2024muon} with learning rate $3\times10^{-6}$
and GSPO clipping $\epsilon=0.003$. For IID training, we sample all 32
tasks at each of 20 steps (11 LIBERO, 10 RoboTwin, 11 RoboLab).
For OOD evaluation, we train on 240 tasks for six steps and evaluate
each checkpoint greedily on four held-out seeds per task. The 48
seen-category tasks use new scenes or object poses. The 17 unseen-category
tasks require manipulation categories absent from training.

\subsection{RoboX for Zero-Shot Robot Manipulation}\label{sec:exp:zeroshot}
\subsubsection{Comparison with Existing Scaffolds}\label{sec:exp:q1}
\TabMain
\textbf{Higher simulation success at comparable output token cost.}
With model weights fixed, RoboX beats the digital scaffold on nine of the
12 model--simulator pairs in Table~\ref{tab:main} and ties it on three.
Average success rises from 75.8\% to 90.0\% on GPT-6-Astra, from 43.3\%
to 55.0\% on Claude-Opus-5, and from 40.8\% to 44.2\% on Qwen3.8-Max.
Output tokens per episode fall by 10.8\% and 7.9\% on the first two models
and rise by 6.2\% on the third. On RoboDojo's long-horizon dual-arm tasks,
success rises from 43.3\% to 80.0\% on GPT-6-Astra and from 23.3\% to
40.0\% on Claude-Opus-5.

\textbf{Real-robot validation.}
On the dual-arm ARX~X5 with GPT-6-Astra (Figure~\ref{fig:teaser}b), RoboX
raises success from 60.0\% (15/25) with Codex to 88.0\% (22/25).
It achieves 5/5 success on \emph{Doll to plate}, \emph{Wipe table}, and
\emph{Cylinder to plate}, 4/5 on \emph{Stack cylinder}, and 3/5 on \emph{Open
drawer}.

\textbf{Removing the digital scaffold alone is insufficient.}
The bare ReAct control $\sigma_0 = (L_0, T_0, S_0)$, which drops the external
digital scaffold without adding robot-centric mechanisms, uses 25.7\% fewer
output tokens on GPT-6-Astra and 13.5\% fewer on Claude-Opus-5 than the digital
scaffold, but lowers average success by 13.3~pp, 4.2~pp, and 2.5~pp across the
three models, falling to 23.3\% on RoboDojo with GPT-6-Astra. Dropping the
digital scaffold alone therefore does not reproduce RoboX's gains.

\textbf{Comparison with a policy-code scaffold.}
On LIBERO, the single-arm benchmark it supports, CaP-X trails both the digital
scaffold and RoboX across all three models: CaP-X, Codex, and RoboX reach
56.7\%, 100.0\%, and 100.0\% on GPT-6-Astra; CaP-X, Claude Code, and RoboX
reach 33.3\%, 60.0\%, and 63.3\% on Claude-Opus-5, and 23.3\%, 33.3\%, and
33.3\% on Qwen3.8-Max.

\subsubsection{Full RoboTwin Comparison with uni-robot-agent}\label{sec:exp:unirobo}
We compare RoboX with \emph{uni-robot-agent}~\citep{yuan2026unirobotagent}
on Qwen3.8-Flash-Next across all 50 RoboTwin tasks. We use two seeds per
task and identical initial states and instructions for both scaffolds.
We cap RoboX at 150 turns and score the same 100 uni-robot-agent
trajectories at both 150 and 300 turns.

\begin{figure}[!htb]
\centering
\includegraphics[width=0.94\linewidth]{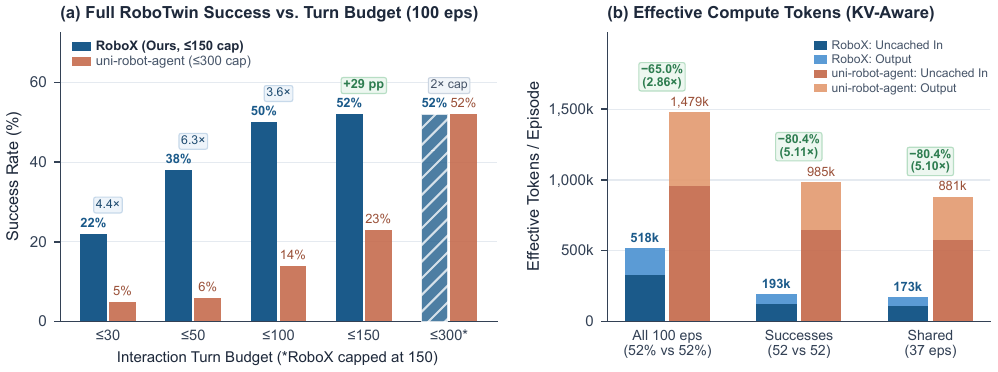}
\caption{\textbf{Zero-shot control on the full RoboTwin suite.}
\textbf{(a)}~Cumulative success by turn budget. At the last point RoboX
remains capped at 150 turns while uni-robot-agent has 300.
\textbf{(b)}~Mean token counts at these caps for all 100 episodes, each
scaffold's 52 successes, and the 37 episodes both solved.}
\label{fig:unirobo-robotwin}
\end{figure}

With a 150-turn budget, RoboX solves 52 of 100 episodes and uni-robot-agent
solves 23, a gap of 29 percentage points (Figure~\ref{fig:unirobo-robotwin}a).
At 300 turns, uni-robot-agent also reaches 52\% success. At equal success
rates, RoboX uses 65.0\% fewer effective tokens per episode after accounting
for KV-cache reuse (Table~\ref{tab:unirobo-main}). On the 37 episodes both
solve, the reduction is 80.4\% (172.8k vs.\ 881.1k tokens,
Figure~\ref{fig:unirobo-robotwin}b). RoboX finishes in fewer turns on 34 of the 37.

\begin{table}[!htb]
\centering
\footnotesize
\modernTableSetup
\setlength{\tabcolsep}{3pt}
\caption{\textbf{Full RoboTwin results on Qwen3.8-Flash-Next.}
Turns and token counts are means over 100 episodes. KV hit is the share
of input tokens reused from cache. Effective tokens count uncached input
(including recomputation after handoffs) plus output.}
\label{tab:unirobo-main}
\begin{tabularx}{\linewidth}{L r r r r r r r}
\toprule
\rowcolor{TableHeader}
\textbf{Scaffold} & \textbf{Turn cap} & \textbf{SR (\%)} & \textbf{Turns}
& \textbf{KV hit (\%)} & \textbf{Uncached in (k)} & \textbf{Out (k)} & \textbf{Effective (k)} \\
\midrule
uni-robot-agent & 150 & 23.0 & 132.6 & 87.3 & 590.8 & 315.2 & 906.0 \\
uni-robot-agent & 300 & 52.0 & 209.7 & 87.2 & 959.2 & 520.1 & 1,479.3 \\
\rowcolor{TableHighlight}
\ours{} & 150 & \textbf{52.0} & \textbf{94.3} & \textbf{96.4} & \textbf{327.0} & \textbf{190.7} & \textbf{517.7} \\
\bottomrule
\end{tabularx}
\end{table}

\Needspace{12\baselineskip}
\subsubsection{Cross-Model Transfer and Cold-Start Gains}\label{sec:exp:q2}
\TabTransfer
We fixed the scaffold during development with Claude-Opus-5 and transferred
it without tuning to three open-weight models (Table~\ref{tab:transfer}).
On DeepSeek-V4.1-Flash, average success rises from 36.7\% to 41.7\% with
5.8\% more output tokens per episode. On Qwen3.8-Flash-Next, success rises
from 25.4\% to 36.7\% with 14.1\% fewer output tokens. On the dense
Qwen3.8-27B, success rises from 5.0\% to 13.3\% ($2.7\times$ the baseline)
while output tokens fall by 40.6\% from 371.5k to 220.7k. RoboX trails
Claude Code on LIBERO for the first two models and on RoboLab for the third.

\subsubsection{Ablation on Tools and Procedural Skills}\label{sec:exp:q3}
\TabToolSkill
With the loop enabled throughout (Table~\ref{tab:tool_skill}), removing
intra-step batching causes the largest drop in success on both models.
Replacing batched calls with discrete calls (\emph{granular tools}) lowers
success from 44.2\% to 25.8\% on Qwen3.8-Max and from 36.7\% to 25.0\% on
Qwen3.8-Flash-Next. Mean turns per episode fall from 69 to 55 on Qwen3.8-Max
and rise from 98 to 106 on Qwen3.8-Flash-Next. Removing geometric and reachability tools in
\emph{minimal tools} also lowers average success by 6.7~pp on Qwen3.8-Max and
10.0~pp on Qwen3.8-Flash-Next, raising turns from 69 to 80 and from 98 to 101.

Procedural skills shorten interaction trajectories on both models: removing
them in \emph{without skills} increases mean turns per episode from 69 to 74 on
Qwen3.8-Max and from 98 to 107 on Qwen3.8-Flash-Next, while average success
drops by 2.5~pp on both models.

\Needspace{14\baselineskip}
\subsection{RoboX for End-to-End Agentic RL}\label{sec:exp:rl}
\subsubsection{IID Gains and Learning Signals}\label{sec:exp:rl:iid}
\begin{figure}[!htb]
\centering
\begin{subfigure}[t]{0.49\linewidth}
  \centering
  \includegraphics[width=\linewidth]{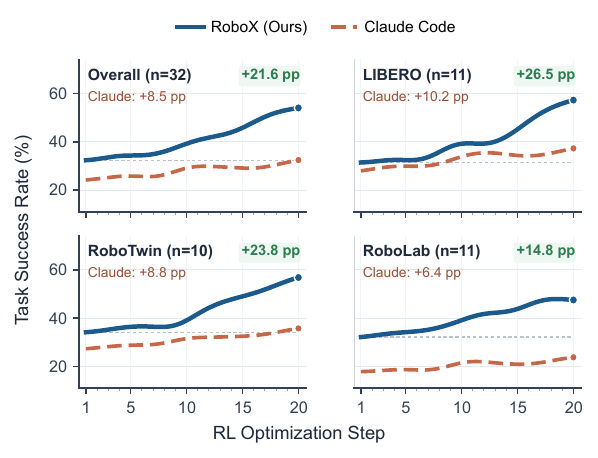}
  \caption{IID training by simulator}
  \label{fig:rl-iid}
\end{subfigure}\hfill
\begin{subfigure}[t]{0.49\linewidth}
  \centering
  \includegraphics[width=\linewidth]{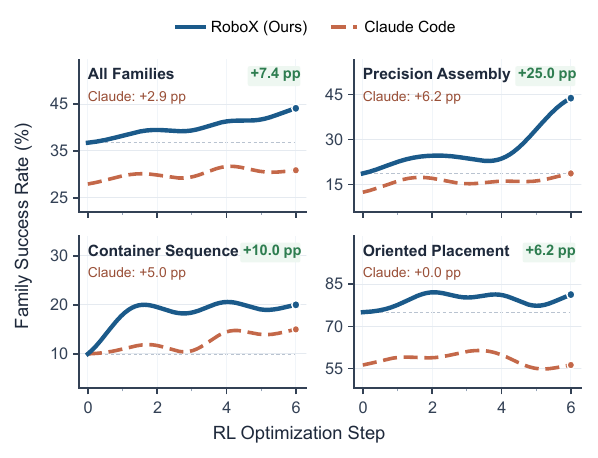}
  \caption{Unseen categories by task family}
  \label{fig:rl-ood-families}
\end{subfigure}
\caption{\textbf{RoboX and Claude Code on Qwen3.8-Flash-Next.}
\textbf{(a)}~IID training (32 tasks, $G{=}8$, 256 episodes per step).
Gaussian smoothing uses $\sigma=1.65$ steps overall and $1.85$ per
simulator. Gains compare raw means over steps~1--3 and~18--20.
\textbf{(b)}~Smoothed greedy success rates ($\mathrm{temp}{=}0$) for 17
unseen-category tasks and three selected families. Gains use raw rates
at steps~0 and~6.}
\label{fig:rl-comparison}
\par\medskip
\TabRolloutGroups
\end{figure}

Figure~\ref{fig:rl-iid} and Table~\ref{tab:rl_groups} examine success and rollout
group composition in the same 32-task training runs on Qwen3.8-Flash-Next.

From steps~1--3 to~18--20, mean success rises from 32.4\% to 54.0\% for RoboX and from 23.8\% to 32.3\% for Claude Code. At step~20, they reach 57.0\% and 34.0\%, respectively.
RoboX improves on 29 of 32 tasks and gains 21.6~pp overall, $2.6\times$ Claude Code's 8.5~pp gain.
Claude Code's final mean nearly matches RoboX's initial mean.
Gains (RoboX vs.\ Claude Code) are
26.5 vs.\ 10.2~pp on LIBERO, 23.8 vs.\ 8.8~pp on RoboTwin, and 14.8 vs.\ 6.4~pp on RoboLab.

Table~\ref{tab:rl_groups} supports the learning-signal mechanism in
Section~\ref{sec:method:rl}. In steps~1--3, all-failure groups account for
8.3\% under RoboX versus 30.2\% under Claude Code, leaving far fewer
zero-gradient groups early on. Across all 20 steps, RoboX has fewer all-failure
groups than Claude Code (5.3\% vs.\ 24.4\%) and more mixed groups
(92.3\% vs.\ 75.0\%). In steps~18--20, only 1.0\% of groups under RoboX
are all failures, compared with 17.7\% under Claude Code.

\subsubsection{Generalization and Trajectory Efficiency}\label{sec:exp:rl:ood}
\begin{figure}[!htb]
\centering
\begin{subfigure}[t]{0.49\linewidth}
  \centering
  \includegraphics[width=\linewidth]{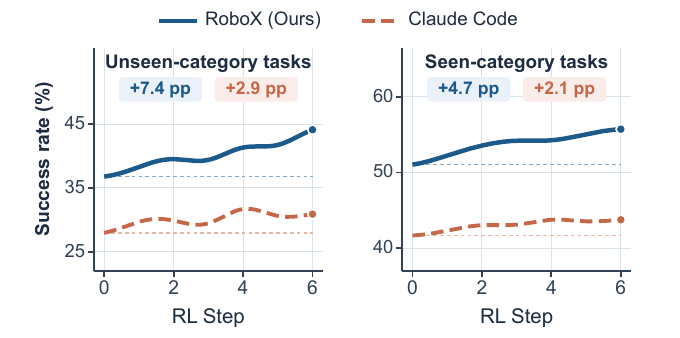}
  \caption{Zero-shot success by task category}
  \label{fig:rl-ood-tasks}
\end{subfigure}\hfill
\begin{subfigure}[t]{0.49\linewidth}
  \centering
  \includegraphics[width=\linewidth]{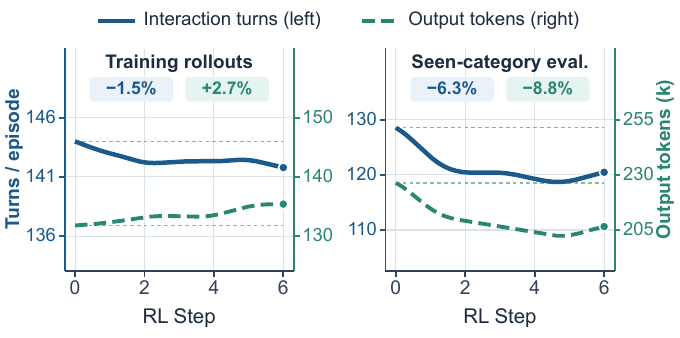}
  \caption{Trajectory length and token use}
  \label{fig:rl-length}
\end{subfigure}
\caption{\textbf{Generalization and interaction cost during multi-task RL on Qwen3.8-Flash-Next.}
\textbf{(a)}~Greedy pass@1 success on 17 unseen-category tasks (68 episodes)
and 48 seen-category tasks (192 episodes).
\textbf{(b)}~Mean turns (left axis) and output tokens (right axis) per
RoboX episode during training rollouts ($\mathrm{temp}{=}1$)
and greedy evaluation on seen-category tasks ($\mathrm{temp}{=}0$).
The step~0 training baseline comes from a separate rollout batch.
Curves are smoothed for display. Text values and step~0 to~6 changes
use unsmoothed data.}
\label{fig:rl-generalization}
\end{figure}

Evaluated greedily at $\mathrm{temp}{=}0$ across multi-task RL checkpoints from step~0 to
step~6, RoboX yields positive zero-shot gains on both held-out sets in
Figure~\ref{fig:rl-ood-tasks}. On the 48 seen-category tasks, RoboX improves
from 51.0\% at step~0 to 55.7\% at step~6, while Claude Code moves from 41.7\%
to 43.8\%, giving RoboX a 12.0~pp lead at step~6. On the 17 unseen-category
tasks, RoboX rises from 36.8\% at step~0 to 44.1\% at step~6, versus
27.9\% to 30.9\% under Claude Code, reaching a 13.2~pp lead; even
Claude Code's unsmoothed peak of 35.3\% at step~4 stays below RoboX at step~0.

\Needspace{6\baselineskip}
Figure~\ref{fig:rl-length} tracks interaction cost $C(\xi)$ during multi-task RL
with the bounded length penalty in
Equation~\ref{eq:reward}. During $\mathrm{temp}{=}1$ rollouts from step~0 to step~6, mean
turns fall by 1.5\% from 144.0 to 141.8, while output tokens rise by
2.7\% from 131.8k to 135.4k. On the 48
seen-category tasks at $\mathrm{temp}{=}0$, rising success from step~0 to step~6 comes
with shorter executions. Mean turns fall by 6.3\% from 128.5 to 120.5, reaching
117.1 at step~5, and output tokens fall by 8.8\% from 226.4k to 206.6k,
reaching 197.3k at step~5.

\subsubsection{Breakdown Across Unseen Task Families}\label{sec:exp:rl:families}
Figure~\ref{fig:rl-ood-families} reports the aggregate over all 17 unseen-category
tasks and highlights three manipulation families covering 13 of them.
The remaining four tasks are included in the aggregate.

\emph{Precision assembly} spans four fine alignment and insertion tasks---tower
stacking, coin-slot insertion, mug-tree hanging, and peg-hole fitting.
From step~0 to step~6, RoboX rises from 18.8\% to 43.8\%, whereas Claude Code moves
from 12.5\% to 18.8\%. On multi-step \emph{container sequences}, RoboX rises
from 10.0\% to 20.0\% versus 10.0\% to 15.0\% for Claude Code. On \emph{oriented
placement}, RoboX improves from 75.0\% to 81.2\%, whereas Claude Code stays at
56.2\%.

\Needspace{5\baselineskip}
\section{Conclusion}\label{sec:conclusion}
We presented RoboX, a specialist-free, robot-centric scaffold that lets a
single VLM ground visual targets, output continuous end-effector poses, and
revise actions in a closed loop via task-level planning with single-step
execution and context handoffs, batched geometric and reachability tools, and procedural skills for physical verification. RoboX improves average zero-shot success over digital scaffolds at
comparable output token cost in simulation. It also outperforms Codex on
the dual-arm robot and CaP-X on LIBERO. RoboX raises cold-start success
on open-weight models and improves both IID and OOD gains under end-to-end RL.

\textbf{Limitations.} API cost restricts ablations to Qwen models, and
real-robot tests cover only five tasks. Performance on small dense models
remains limited by model capacity. We train with RL only in simulation,
and each run requires 128 H100 GPUs. Multi-turn VLM latency and
force-free quasi-static control limit dynamic or compliant manipulation.

\clearpage
\renewcommand{\bibfont}{\footnotesize}
\setlength{\bibsep}{4pt plus 1pt minus 1pt}
\bibliographystyle{unsrtnat}
\bibliography{main}
\end{document}